\documentclass[letterpaper]{article} 
\usepackage{aaai2027}  

\usepackage[hyphens]{url}  
\usepackage{graphicx} 
\usepackage{natbib}  
\usepackage{caption} 
\usepackage{algorithm}
\usepackage{algorithmic}

\usepackage{amsmath}
\usepackage{amssymb}
\usepackage{bm}

\usepackage{etoolbox}
\AtBeginEnvironment{equation}{\small}

\usepackage{newfloat}
\usepackage{listings}
\DeclareCaptionStyle{ruled}{labelfont=normalfont,labelsep=colon,strut=off} 
\floatstyle{ruled}
\newfloat{listing}{tb}{lst}{}
\floatname{listing}{Listing}

\usepackage{booktabs}
\usepackage{tabularx}
\usepackage{multirow}
\usepackage{pifont}
\usepackage{colortbl}
\newcolumntype{Y}{>{\centering\arraybackslash}X}
\definecolor{HypImageLoc}{HTML}{1F5F8B}
\definecolor{HypImageAbn}{HTML}{8EC5E8}
\definecolor{HypReportLoc}{HTML}{5A0000}
\definecolor{HypReportAbn}{HTML}{FFD0D0}
\newcommand{\hypdot}[1]{\textcolor{#1}{\raisebox{0.05ex}{\large$\bullet$}}}

\title{Disentangling What and Where: Distributional Hyperbolic Alignment for Language-Guided Medical Image Segmentation}
\author{
    Jian Shi\textsuperscript{\rm 1},
    Biren Xiao\textsuperscript{\rm 1},
    Xiaopeng Dong\textsuperscript{\rm 2},
    Junqin Bai\textsuperscript{\rm 2},\\
    Pingping Zhang\textsuperscript{\rm 3}\corresponding,
    Bo Zhang\textsuperscript{\rm 2},
    Rui Xu\textsuperscript{\rm 1},
    Haojie Li\textsuperscript{\rm 4}
}
\affiliations{
    \textsuperscript{\rm 1}School of Software Technology, Dalian University of Technology, China\\
    \textsuperscript{\rm 2}Department of Cardiology, The First Affiliated Hospital of Dalian Medical University, China\\
    \textsuperscript{\rm 3}School of Future Technology, Dalian University of Technology, China\\
    \textsuperscript{\rm 4}College of Computer Science and Engineering, Shandong University of Science and Technology, China\\

    zhpp@dlut.edu.cn
}
\begin{document}
%
%

\maketitle
\begin{abstract}
Language-Guided Medical Image Segmentation (LMIS) aims to delineate specific lesions or anatomical structures guided by clinical reports.
Existing methods generally encode reports as holistic representations, failing to exploit their inherent anatomical hierarchies.
Clinical reports specify \textit{where} a lesion occurs and \textit{what} abnormality is present, offering explicit location--abnormality containment priors for precise segmentation.
In this work, we propose the Distributional Hyperbolic Alignment Network (DHA-Net), a framework that models cross-modal anatomical hierarchies in hyperbolic space via three modules:
(1) the Structured Text Decomposition (STD) module, which disentangles holistic reports into distinct location and abnormality descriptions;
(2) the Hyperbolic Hierarchical Alignment (HHA) module, comprising the Relative Hyperbolic Gaussian Aggregation (RHGA) mechanism to formulate decoupled entities as location-anchored hyperbolic pseudo-Gaussian distributions, and the Bures--Wasserstein-inspired Dual Optimal-Transport Alignment Loss (DOTA-Loss) to encourage intra-modal containment and cross-modal semantic alignment;
and (3) the Memory-Aware Feature Aggregation (MFA) module, which leverages holistic context to adaptively retrieve the aligned hierarchical semantics and incorporate them into dense predictions.
Experiments on the MosMedData+ and QaTa-COV19 datasets demonstrate that DHA-Net achieves state-of-the-art performance.
Code is available at \url{https://github.com/anaanaa/DHA-Net}.

\end{abstract}
%
%

\section{Introduction}
\label{sec:introduction}

\begin{figure}[t]
\centering
\includegraphics[width=1\columnwidth]{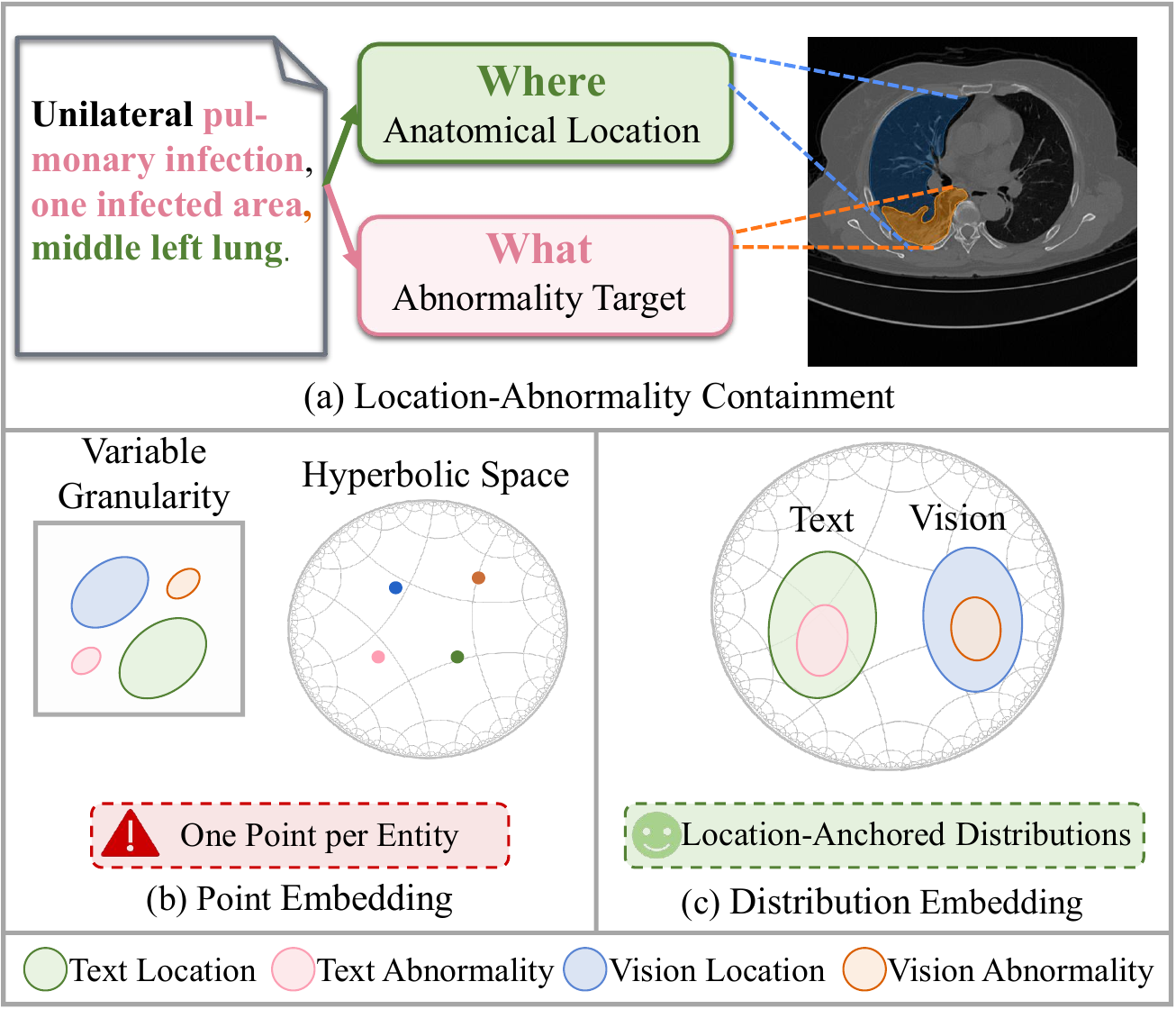}
\caption{(a) Clinical reports exhibit location-abnormality containment. (b) Point-based hyperbolic embeddings ignore semantic dispersion. (c) Our method explicitly captures both anatomical containment and semantic granularity. }
\label{fig:motivation}
\end{figure}

Language-Guided Medical Image Segmentation (LMIS) \cite{li2024lvit,huang2025reclmis,guo2024common,yu2025frequency} aims to delineate specific lesions or anatomical structures by leveraging the rich semantic priors embedded in clinical reports.
Existing methods integrate linguistic cues via cross-attention, contrastive reconstruction, and cross-scale alignment~\cite{guo2024common,huang2025reclmis,xue2026progressive}, alleviating the visual ambiguities of vision-only models~\citep{shi2022semantic,zhang20263d} on indistinct lesion boundaries and complex anatomical structures.

Most current approaches~\citep{huang2021gloria,li2024lvit} directly compress the clinical report into a holistic textual embedding and rely on unstructured cross-modal matching, which conflates anatomical context with lesion appearance and often causes localization drift or over-segmentation.
In fact, a clinical report inherently follows an anatomical hierarchy. As illustrated in Figure~\ref{fig:motivation}(a), a clinical report naturally answers two questions: \textit{where} the lesion occurs and \textit{what} abnormality is present.
This provides a clear containment relationship, where the broader anatomical region acts as a parent containing the abnormality as its child.
Correspondingly, a similar structural relationship exists within images.
Clinical text also spans a broader semantic scope than visual regions, enabling the textual hierarchy to guide the corresponding visual structures.
Modeling such a hierarchy requires a representation space that can preserve parent--child relationships while capturing variations in semantic granularity.
Hyperbolic geometry provides a natural foundation for hierarchical modeling, as its exponential volume growth embeds tree-like structures with low distortion~\cite{nickel2017poincare,khrulkov2020hyperbolic}.
However, most hyperbolic methods ~\cite{ghadimi2022hyperbolic,desai2023hyperbolic} map each entity feature independently from the origin to a deterministic point, encoding hierarchical depth primarily through radial distance (Figure 1(b)).
Such point-based formulations conflate an entity's semantic center with its variable coverage and dispersion, which are essential for capturing differences in anatomical scales, lesion morphologies, and textual ambiguity.
Although probabilistic hyperbolic methods~\cite{nagano2019wrapped,qiao2025hyden} introduce distributional representations to model dispersion, they still rely on independent origin-based mapping and lack relative constraints between parent and child entities, which can lead to spatial drift.

Motivated by the above observations, we propose the Distributional Hyperbolic Alignment Network (DHA-Net), which models cross-modal anatomical hierarchies in hyperbolic space to guide dense prediction.
The framework consists of three modules: Structured Text Decomposition (STD), Hyperbolic Hierarchical Alignment (HHA), and Memory-Aware Feature Aggregation (MFA).
Specifically, STD decomposes holistic reports into distinct location and abnormality descriptions, establishing clinical entities for subsequent hierarchical modeling.
Building on these entities, HHA captures their hierarchical dependencies and establishes cross-modal correspondence via two complementary components.
The Relative Hyperbolic Gaussian Aggregation (RHGA) mechanism models decoupled entities as location-anchored hyperbolic pseudo-Gaussians, keeping each abnormality close to and more compact than the corresponding anatomical parent.
In addition, the Dual Optimal-Transport Alignment Loss (DOTA-Loss) employs an Intra-Modal Encapsulation Loss (IM-Loss) to encourage location--abnormality containment within each modality and a Cross-Modal Alignment Loss (CM-Loss) to promote distribution-level semantic alignment across modalities.
Finally, MFA leverages global textual context to retrieve decoupled hierarchical cues and propagate the hyperbolic anatomical priors into dense predictions.
Experiments on the MosMedData+ and QaTa-COV19 datasets demonstrate that DHA-Net achieves state-of-the-art performance.

Our main contributions are summarized as follows:
\begin{itemize}
    \item We propose DHA-Net, a framework for LMIS that overcomes the limitations of holistic text--image alignment through hierarchical anatomical modeling, where the STD module disentangles clinical reports into location and abnormality entities.

    \item We introduce the HHA module, combining the RHGA mechanism to formulate location-anchored hyperbolic pseudo-Gaussian distributions with the DOTA-Loss to encourage intra-modal containment and cross-modal semantic alignment.
    \item We develop the MFA module, which leverages global textual context to adaptively retrieve hierarchical cues and propagate anatomical priors into dense predictions.
    \item Extensive experiments on the MosMedData+ and QaTa-COV19 datasets demonstrate that DHA-Net achieves state-of-the-art performance.
\end{itemize}
%
%

\begin{figure*}[t]
\centering
\includegraphics[width=1.0\textwidth]{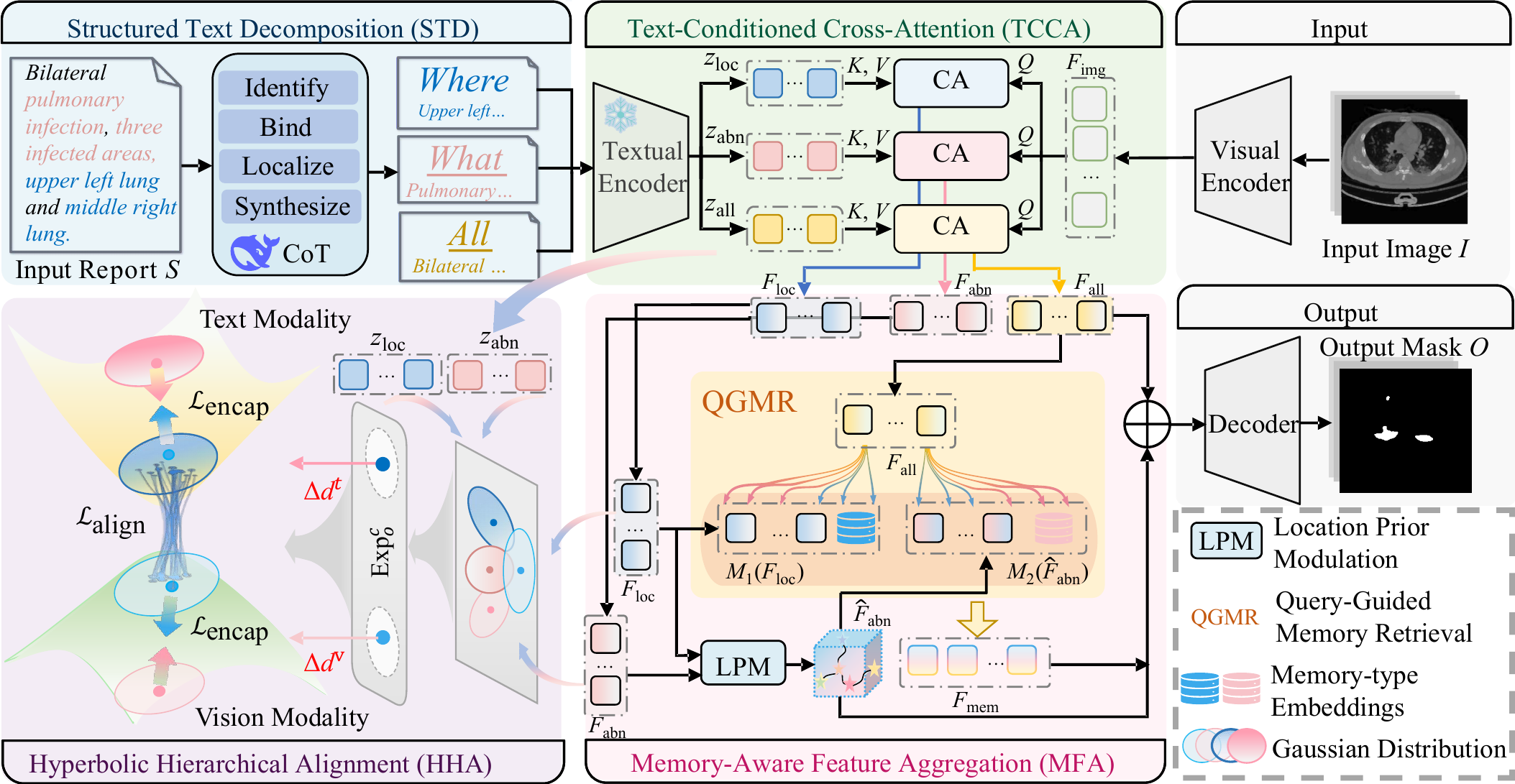}
\caption{Overall architecture of DHA-Net. Given an image and clinical report, STD decouples the report into location and abnormality entities, which interact with visual features via TCCA. HHA then models these decoupled representations as location-anchored hyperbolic pseudo-Gaussians for hierarchical cross-modal alignment, and MFA adaptively aggregates the aligned priors to guide dense prediction.}
\label{fig2}
\end{figure*}

\section{Related Work}
\paragraph{Language-Guided Medical Image Segmentation.} LMIS leverages clinical reports to enhance anatomical structure and lesion delineation~\cite{zhao2025foundation,ye2025prolearn,yuan2025tgsam2}.
Early approaches injected global or attribute-specific textual cues into segmentation backbones via size descriptors~\cite{tomar2022tganet}, spatial prompts~\cite{zhong2023ariadne}, cross-position attention~\cite{lee2023text}, or paired image--report supervision~\cite{li2024lvit,guo2024common,hu2024lga}.
To overcome the coarse visual--textual alignment of such feature injection, recent methods ~\cite{yu2025frequency,pan2026evivlm,zeng2026tevia,xue2026progressive} introduce explicit fine-grained cross-modal interaction and multi-scale alignment.
Despite these great advances, existing LMIS frameworks still encode clinical reports as holistic embeddings, overlooking the inherent anatomical containment between location and abnormality.
Clinical information extraction~\cite{jain2021radgraph,delbrouck2024radgraphxl,zhao2024ratescore} captures anatomical--pathological relations, chain-of-thought prompting~\cite{wei2022chain,khot2023decomposed,chen2025towards} enables structured multi-step reasoning, and hierarchical information aggregation~\cite{liu2026multiview} facilitates multimodal diagnosis. However, controlled semantic disentanglement and hierarchical prior propagation for dense LMIS remain underexplored.
In contrast, our framework explicitly factorizes holistic reports into location and abnormality semantics via structured decomposition and adaptively propagates the hierarchical priors into dense predictions through memory-aware aggregation.
\paragraph{Hyperbolic and Distributional Representation Learning.}
Hyperbolic geometry embeds hierarchies via exponential volume growth~\cite{nickel2017poincare,nickel2018learning}, laying the foundation for hyperbolic neural networks~\cite{ganea2018hyperbolic_nn} and entailment cones~\cite{ganea2018hyperbolic}.
These advances have been extended to computer vision~\cite{khrulkov2020hyperbolic,liu2020hyperbolic,ghadimi2022hyperbolic}, vision--language learning~\cite{desai2023hyperbolic,pal2025compositional}, and medical image analysis~\cite{gonzalez2025hyperbolic,wang2026h2al,zhang2026hyperst}.
However, deterministic point-based embeddings conflate an entity's semantic center with its variable spatial or semantic coverage.
To model uncertainty and granularity, distributional representations have been developed via Wasserstein elliptical embeddings~\cite{muzellec2018generalizing} and probabilistic image--text embeddings~\cite{chun2024improved}.
Subsequent works extended this paradigm to hyperbolic manifolds using wrapped normal distributions~\cite{nagano2019wrapped}, optimal transport~\cite{alvarez2020unsupervised}, and holistic medical image--report density embeddings~\cite{qiao2025hyden}.
Nevertheless, existing methods neither parameterize abnormality distributions relative to their anatomical-location parents nor jointly align fine-grained containment hierarchies across modalities for dense prediction.
In contrast, we introduce location-anchored hyperbolic pseudo-Gaussian aggregation and a Bures--Wasserstein-inspired dual optimal-transport objective to encourage intra-modal encapsulation and cross-modal alignment.
%
%

\section{Preliminary}
\paragraph{Hyperbolic Lorentz Model.}
In this work, we adopt the Lorentz model of hyperbolic geometry~\cite{nickel2018learning}.
For a negative curvature $-c$ with $c>0$, the $n$-dimensional Lorentz manifold is defined as:
{\small
\begin{equation}
    \mathbb{L}_{c}^{n}
    = \Bigl\{\,x\in\mathbb{R}^{n+1}\mid
      \langle x,x \rangle_{\mathcal{L}}=-\tfrac{1}{c},\ x_{0}>0\,\Bigr\},
    \label{eq:lorentz}
\end{equation}
}%
where $\langle \cdot, \cdot \rangle_{\mathcal{L}}$ denotes the Lorentz inner product. The geodesic distance between two points is given by:
{\small
\begin{equation}
    d_{\mathcal{L}}(x, y) = \frac{1}{\sqrt{c}} \cdot \text{arccosh}\left( -c \langle x, y \rangle_{\mathcal{L}} \right).
\end{equation}
}%
Here, the canonical origin ${o}=(\sqrt{1/c},0,\dots,0)$ is adopted as the reference point. For any $x\in\mathbb{L}_{c}^{n}$, the corresponding tangent space is defined as the Lorentz-orthogonal subspace:
{\small
\begin{equation}
    \mathcal{T}_{x}\mathbb{L}_{c}^{n} = \left\{ u \in \mathbb{R}^{n+1} \mid \langle u, x \rangle_{\mathcal{L}} = 0 \right\}
    \label{eq:tangent_space}.
\end{equation}
}%
Here, the exponential map projects $u \in \mathcal{T}_{x}\mathbb{L}_{c}^{n}$ onto $\mathbb{L}_{c}^{n}$ along the geodesic from $x$:
{\small
\begin{equation}
    \operatorname{Exp}_{x}^{c}(u) = \cosh\left(\sqrt{c}\,\|u\|_{\mathcal{L}}\right) x + \sinh\left(\sqrt{c}\,\|u\|_{\mathcal{L}}\right) \frac{u}{\sqrt{c}\,\|u\|_{\mathcal{L}}},
    \label{eq:expmap}
\end{equation}
}%
where $\|u\|_{\mathcal{L}} = \sqrt{\langle u, u \rangle_{\mathcal{L}}}$ denotes the Lorentzian norm.
\paragraph{Wasserstein Distance.}
Optimal Transport (OT) compares probability distributions via the Wasserstein distance, which measures the minimum cost of transporting one distribution to another~\cite{peyre2019computational}.
Given two probability measures $\mu,\nu\in\mathcal{P}_{p}(M)$ on a metric space $(M, d_{M})$, the $p$-Wasserstein distance is defined as:
{\small
\begin{equation}
    W_{p}(\mu,\nu)
    = \Bigl(\min_{\gamma\in\Pi(\mu,\nu)}
      \int_{M\times M} d_{M}(x,y)^{p}\,
      \mathrm{d}\gamma(x,y)\Bigr)^{1/p},
    \label{eq:wasserstein}
\end{equation}
}%
where $\Pi(\mu,\nu)$ denotes the set of all couplings, i.e., \ joint
distributions whose marginals coincide with $\mu$ and $\nu$.
%
%

\section{Method}
Given an image $I$ and clinical report $S$, DHA-Net aims to predict a segmentation mask $O$ under the guidance of textual semantics.
First, the STD module disentangles $S$ into location ($T_{\mathrm{loc}}$) and abnormality ($T_{\mathrm{abn}}$) texts, which are encoded into textual embeddings $z_{i}$ ($i\in\{\mathrm{loc},\mathrm{abn},\mathrm{all}\}$).
Meanwhile, a U-Net encoder extracts the visual embedding $F_{\mathrm{img}}$.
Then, through Text-Conditioned Cross-Attention (TCCA) blocks, we obtain text-aware visual tokens $F_{i}$.

To explicitly model the anatomical hierarchy, the HHA module projects the decoupled visual ($F_{\mathrm{loc}}, F_{\mathrm{abn}}$) and textual (${z}_{\mathrm{loc}}, {z}_{\mathrm{abn}}$) representations into hyperbolic space as location-anchored pseudo-Gaussian distributions, optimizing them via DOTA-Loss to encourage intra-modal containment and cross-modal alignment.
Finally, the MFA module organizes $F_{\mathrm{loc}}$ and $F_{\mathrm{abn}}$ into a dual-semantic memory bank and uses the holistic feature $F_{\mathrm{all}}$ as a query to adaptively retrieve these hierarchical cues, which are subsequently decoded to generate the final segmentation mask $O$.

\subsection{Structured Text Decomposition}
\begin{figure}[t]
\centering
\includegraphics[width=1\columnwidth]{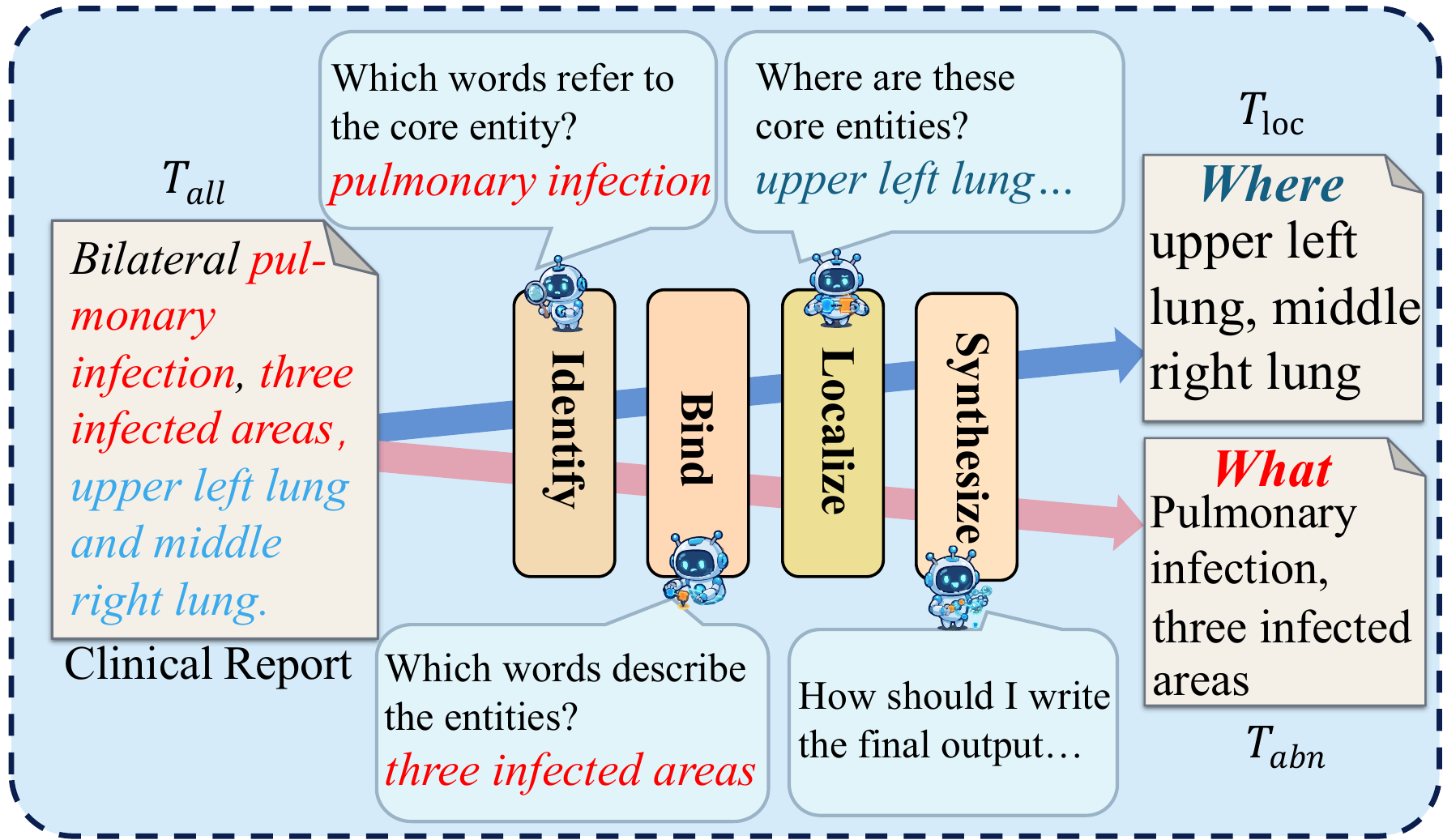}
\caption{Details of the STD module. A four-step reasoning chain extracts
the location description ($T_{\mathrm{loc}}$) and the abnormality
description ($T_{\mathrm{abn}}$) from the full clinical report
($T_{\mathrm{all}}$) to facilitate hierarchical modeling.}
\label{fig:scot}
\end{figure}

To provide disentangled semantic guidance for hierarchical modeling, the Structured Text Decomposition (STD) module operates as an offline pipeline that explicitly disentangles a holistic report $S$ into  a location prompt $T_{\mathrm{loc}}$ (\textit{where} it occurs) and an abnormality prompt $T_{\mathrm{abn}}$ (\textit{what} is present).
As illustrated in Figure~\ref{fig:scot}, we employ a large language model (DeepSeek-V4-Pro) to perform four ordered reasoning steps for accurate semantic separation.
First, the \textbf{Identify} step extracts the core abnormality entities (e.g., infections, opacities, and nodules), thereby anchoring the segmentation target.
Second, the \textbf{Bind} step attaches descriptors of quantity, morphology, and signal or density to their corresponding entities, forming self-contained abnormality phrases that preserve the clinical semantics.
Third, the \textbf{Localize} step extracts anatomical expressions delineating the organ, laterality, region, and spatial extent, thereby isolating location cues from pathological content.
Finally, the \textbf{Synthesize} step compiles the resulting phrases into $T_{\mathrm{loc}}$ and $T_{\mathrm{abn}}$, ensuring that the two prompts remain mutually disentangled while preserving semantic fidelity to the holistic report $T_{\mathrm{all}}$.

\begin{figure*}[t]
\centering
\includegraphics[width=\textwidth]{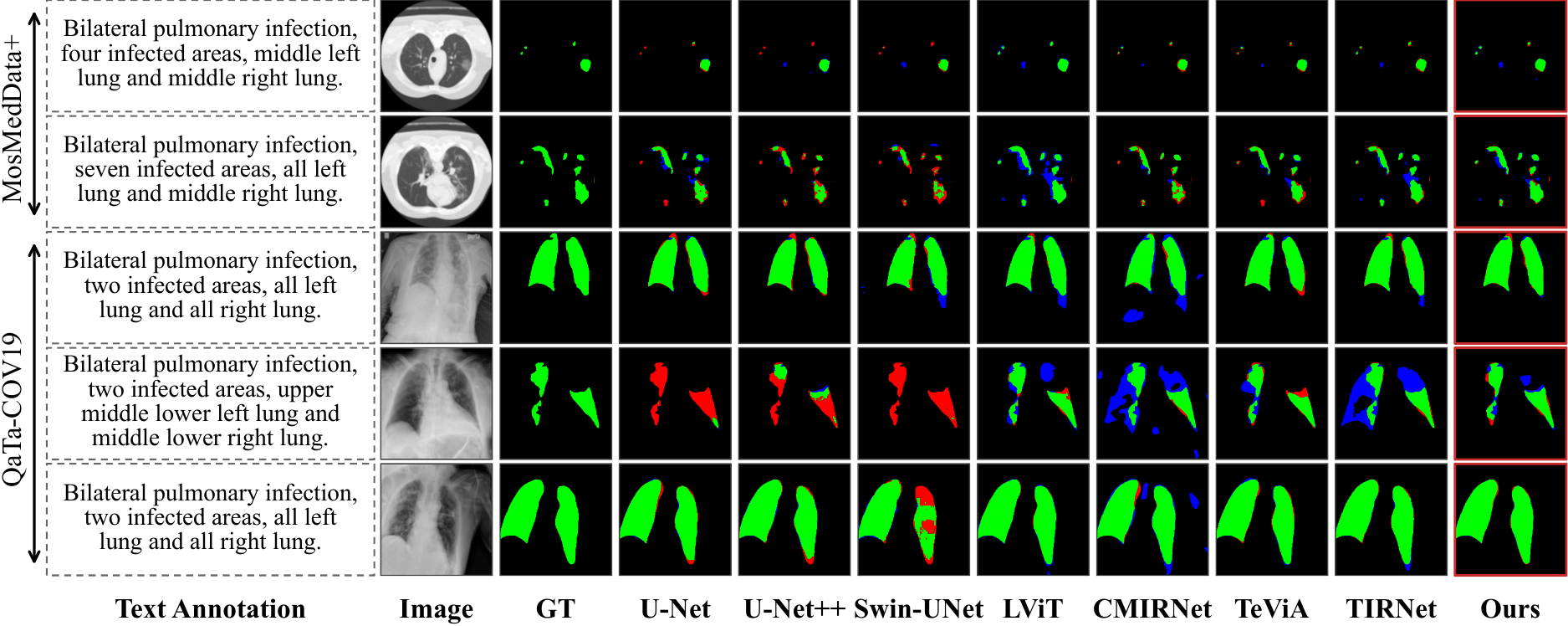}
\caption{Qualitative comparison on MosMedData+ (top) and QaTa-COV19 (bottom). Results of our DHA-Net are highlighted with red borders. Green, red, and blue denote true positives (TP), false negatives (FN), and false positives (FP), respectively.}
\label{fig:qualitative}
\end{figure*}

\subsection{Hyperbolic Hierarchical Alignment}
To preserve location--abnormality containment and achieve distribution-level cross-modal alignment, we introduce the Hyperbolic Hierarchical Alignment (HHA) module.
This module comprises two key components: the Relative Hyperbolic Gaussian Aggregation (RHGA) mechanism and the Dual Optimal-Transport Alignment Loss (DOTA-Loss).
\paragraph{Relative Hyperbolic Gaussian Aggregation.}
For each modality $m \in \{v, t\}$, we first obtain compact vectors $e_{\mathrm{loc}}^{m}, e_{\mathrm{abn}}^{m} \in \mathbb{R}^{d}$ by applying spatial average pooling to $(F_{\mathrm{loc}}, F_{\mathrm{abn}})$ and masked mean pooling to $(z_{\mathrm{loc}}, z_{\mathrm{abn}})$.
Subsequently, the location representation, which serves as the parent node of the anatomical hierarchy, is linearly projected to a spatial tangent coordinate $\mu_{\mathrm{loc}}^{m} \in \mathbb{R}^{n}$ at the canonical origin $o$ and an isotropic dispersion $\beta_{\mathrm{loc}}^{m} > 0$:
{\small
\begin{equation}
\begin{aligned}
\mu_{\mathrm{loc}}^m
  &= W_{\mu}^m e_{\mathrm{loc}}^m
     + b_{\mu}^m, \\
\beta_{\mathrm{loc}}^m
  &= \operatorname{softplus}\!\left(
     W_{\beta}^m e_{\mathrm{loc}}^m
     + b_{\beta}^m\right) + \epsilon,
\end{aligned}
\end{equation}
}%
where $W_{\mu}^{m}\in\mathbb{R}^{n\times d}$, $W_{\beta}^{m}\in\mathbb{R}^{1\times d}$, $b_{\mu}^{m}\in\mathbb{R}^{n}$, and $b_{\beta}^{m}\in\mathbb{R}$ are learnable projection parameters, $\operatorname{softplus}(\cdot)$ ensures $\beta_{\mathrm{loc}}^{m}>0$, and $\epsilon>0$ is a small constant for numerical stability.

To construct the location hyperbolic pseudo-Gaussian distribution, the tangent mean ${\mu}^{m}_{\mathrm{loc}}$ is projected onto the Lorentz manifold utilizing the exponential map at the origin:
{\small
\begin{equation}
    \hat{\mu}^{m}_{\mathrm{loc}}
    = \operatorname{Exp}^c_{o}\!\bigl([0;\mu^{m}_{\mathrm{loc}}]\bigr).
    \label{eq:anchor}
\end{equation}
}%
Combining this hyperbolic center $\hat{\mu}_{\mathrm{loc}}^{m}$ with isotropic dispersion $\beta_{\mathrm{loc}}^{m}$ yields the location pseudo-Gaussian distribution:
{\small
\begin{equation}
    \mathcal{G}_{\mathrm{loc}}^{m} = \mathcal{N}(\hat{\mu}_{\mathrm{loc}}^{m}, \beta_{\mathrm{loc}}^{m}I_{n}),
\end{equation}
}%
where $\beta_{\mathrm{loc}}^{m}I_{n}$ is the isotropic covariance quantifying the semantic uncertainty of the location distribution.

The abnormality hyperbolic pseudo-Gaussian distribution $\mathcal{G}_{\mathrm{abn}}^{m}=\mathcal{N}(\hat{\mu}_{\mathrm{abn}}^{m},\beta_{\mathrm{abn}}^{m}I_{n})$ is parameterized relative to the location anchor rather than independently from the origin.
 Specifically, a linear layer predicts a displacement vector $\Delta d^{m}=W^{m}_{\Delta}e^{m}_{\mathrm{abn}}+b^{m}_{\Delta}$, which is projected onto the tangent space at the hyperbolic location anchor $\hat{\mu}^{m}_{\mathrm{loc}}$ and mapped along its geodesic.
Meanwhile, the abnormality dispersion $\beta_{\mathrm{abn}}^{m}$ is derived by scaling the location dispersion:
{\small
\begin{equation}
\begin{aligned}
\hat{\mu}_{\mathrm{abn}}^{m}
  &= \operatorname{Exp}_{\hat{\mu}_{\mathrm{loc}}^{m}}^{c}
     \bigl(\Delta d^{m}\bigr), \\
\beta_{\mathrm{abn}}^{m}
  &= \beta_{\mathrm{loc}}^{m} \cdot
     \sigma\bigl(W_{\mathrm{abn}}^{m}e_{\mathrm{abn}}^{m}
     + b_{\mathrm{abn}}^{m}\bigr),
\end{aligned}
\end{equation}
}%
where $\sigma(\cdot)$ is the sigmoid activation function ensuring $0 < \beta_{\mathrm{abn}}^{m} < \beta_{\mathrm{loc}}^{m}$.
This relative aggregation promotes the hierarchical relation between location and abnormality while maintaining their proximity on the Lorentz manifold.
\paragraph{Dual Optimal-Transport Alignment Loss.}
Given the hyperbolic pseudo-Gaussians $\{\mathcal{G}_{\mathrm{loc}}^{m}, \mathcal{G}_{\mathrm{abn}}^{m}\}_{m\in\{v,t\}}$, we introduce the Dual Optimal-Transport Alignment Loss (DOTA-Loss)  to preserve the parent–child structure within each
modality while establishing distribution-level alignment across modalities.
For Euclidean isotropic Gaussians $\mathcal{G}_{i}=\mathcal{N}(\mu_{i},\beta_{i}I_{n})$, the Wasserstein distance admits a Bures--Wasserstein decomposition into center and dispersion discrepancies~\cite{gelbrich1990formula,muzellec2018generalizing}:
{\small
\begin{equation}
    W_{2}^{2}(\mathcal{G}_{1},\mathcal{G}_{2})=\|\mu_{1}-\mu_{2}\|_{2}^{2}+n(\sqrt{\beta_{1}}-\sqrt{\beta_{2}})^{2}.
\end{equation}
}%
Inspired by this decomposition, we formulate a hyperbolic discrepancy on the Lorentz manifold by replacing the Euclidean center cost with the squared Lorentzian geodesic distance while retaining the dimension-dependent Bures term:
{\small
\begin{equation}
    D_{\mathrm{HBW}}^{2}(\mathcal{G}_{1},\mathcal{G}_{2})=d_{\mathcal{L}}^{2}(\hat{\mu}_{1},\hat{\mu}_{2})+\kappa n(\sqrt{\beta_{1}}-\sqrt{\beta_{2}})^{2},
\end{equation}
}%
where $d_{\mathcal{L}}$ is the geodesic distance on $\mathbb{L}_{c}^{n}$, and $\kappa>0$ balances the dispersion discrepancy against the center distance.
This OT-inspired hyperbolic discrepancy forms the basis of the following intra-modal and cross-modal objectives.
\paragraph{Intra-Modal Encapsulation Loss.}
Within each modality $m \in \{v, t\}$, the location pseudo-Gaussian serves as the parent distribution, whereas the abnormality pseudo-Gaussian constitutes its subordinate child. We encourage this containment relation using:
{\small
\begin{equation}
{\small
\begin{aligned}
\mathcal{L}_{\mathrm{encap}}
&=
\frac{1}{B}
\sum_{i=1}^{B}
\sum_{m\in\{v,t\}}
\Big[
d_{\mathcal L}^{2}
\bigl(
\hat{\mu}_{\mathrm{abn},i}^{m},
\hat{\mu}_{\mathrm{loc},i}^{m}
\bigr)
\\
&\quad+
\bigl[
\kappa_1
\bigl(
\beta_{\mathrm{abn},i}^{m}
-
\beta_{\mathrm{loc},i}^{m}
\bigr)
+
\gamma_{\mathrm{encap}}
\bigr]_{+}
\Big],
\end{aligned}
}
\label{eq:encap}
\end{equation}
}%
where $B$ is the batch size, $[x]_{+} = \max(x, 0)$, $\kappa_{1} > 0$ weights the dispersion term, and $\gamma_{\mathrm{encap}} > 0$ denotes the containment margin.
The center-distance term keeps the abnormality distribution close to its location anchor, while the one-sided dispersion hinge encourages it to remain strictly more compact than the location distribution.
\paragraph{Cross-Modal Alignment Loss.}
We establish cross-modal correspondence by aligning the visual and textual location pseudo-Gaussians, as the abnormality distributions are parameterized relative to their location anchors:
{\small
\begin{equation}
\begin{aligned}
\mathcal{L}_{\mathrm{align}} = \frac{1}{B} \sum_{i=1}^{B} \Big[
  & d_{\mathcal{L}}^{2}(\hat{\mu}_{\mathrm{loc},i}^{v}, \hat{\mu}_{\mathrm{loc},i}^{t})
  + \kappa_{2} n\big(\sqrt{\beta_{\mathrm{loc},i}^{v}} - \sqrt{\beta_{\mathrm{loc},i}^{t}}\big)^{2} \\
  & + \big[\kappa_{3}(\beta_{\mathrm{loc},i}^{v} - \beta_{\mathrm{loc},i}^{t}) + \gamma_{\mathrm{align}}\big]_{+}
\Big],
\end{aligned}
\label{eq:align}
\end{equation}
}%
where $\kappa_{2}, \kappa_{3} > 0$ are dispersion weighting coefficients and $\gamma_{\mathrm{align}} > 0$ denotes the cross-modal dispersion margin.
The first term aligns the two location centers, the second regularizes their dispersion mismatch, and the one-sided hinge term encourages the textual location distribution to cover a broader semantic region than its visual counterpart.

\begin{table*}[t]
\centering
{\small
\setlength{\tabcolsep}{0.55mm}
\defcitealias{ronneberger2015u}{Ronneberger et~al.\ 2015}%
\begin{tabular}{@{}*{12}{c}@{}}
\toprule
\multirow{2}{*}{Method} &
\multirow{2}{*}{Source} &
\multirow{2}{*}{Params~(M)} &
\multirow{2}{*}{FLOPs~(G)} &
\multicolumn{4}{c}{MosMedData+} &
\multicolumn{4}{c}{QaTa-COV19} \\
\cmidrule(lr){5-8}\cmidrule(lr){9-12}
& & & &
m-Dice & m-IoU & g-Dice & g-IoU &
m-Dice & m-IoU & g-Dice & g-IoU \\
\midrule
U-Net~\citepalias{ronneberger2015u}
& MICCAI 2015 & 14.80 & 50.30
& 62.52 & 49.24 & 72.38 & 56.71
& 78.46 & 68.59 & 86.66 & 76.47 \\

U-Net++~\cite{zhou2018unet++}
& DLMIA 2018 & 74.50 & 94.60
& 69.74 & 57.39 & 80.19 & 66.93
& 79.55 & 70.21 & 87.76 & 78.19 \\

nnUNet~\cite{isensee2021nnu}
& Nat.\ Methods 2021 & 19.10 & 412.70
& 73.18 & 61.02 & 80.46 & 67.31
& 79.13 & 69.69 & 87.37 & 77.57 \\

Swin-UNet~\cite{cao2022swin}
& ECCVW 2022 & 82.30 & 67.30
& 65.94 & 52.35 & 77.85 & 63.73
& 77.29 & 67.55 & 86.44 & 76.12 \\
\midrule
GLoRIA~\cite{huang2021gloria}
& ICCV 2021 & 45.60 & 60.80
& 70.11 & 56.75 & 79.31 & 65.71
& 79.51 & 70.36 & 88.25 & 78.97 \\

LAVT~\cite{yang2022lavt}
& CVPR 2022 & 118.60 & 83.80
& 73.66 & 60.74 & 80.66 & 67.58
& 78.87 & 69.35 & 87.56 & 77.88 \\

TGANet~\cite{tomar2022tganet}
& MICCAI 2022 & 19.80 & 41.90
& 70.73 & 57.90 & 80.06 & 66.75
& 80.41 & 71.24 & 88.45 & 79.29 \\

AT~\cite{zhong2023ariadne}
& MICCAI 2023 & 44.00 & 22.40
& 72.41 & 58.63 & 78.53 & 64.65
& 79.57 & 69.48 & 87.19 & 77.30 \\

LViT~\cite{li2024lvit}
& IEEE TMI 2024 & 29.70 & 54.10
& 74.52 & 61.15 & 76.64 & 62.12
& 83.40 & 74.78 & 90.63 & 82.86 \\

CMIRNet~\cite{xu2024cmirnet}
& IEEE TCSVT 2024 & 239.80 & 134.50
& 73.88 & 60.25 & 79.64 & 66.17
& 79.63 & 69.87 & 87.45 & 77.71 \\

LGA~\cite{hu2024lga}
& MICCAI 2024 & 8.24 & 381.10
& 74.53 & 61.10 & 80.55 & 67.43
& 83.46 & 74.50 & 89.85 & 81.56 \\

RecLMIS~\cite{huang2025reclmis}
& IEEE TMI 2025 & 23.70 & 24.10
& 74.61 & 61.38 & 79.74 & 66.30
& \textbf{84.90} & 76.61 & 91.31 & 84.01 \\

TeViA~\cite{zeng2026tevia}
& IEEE TMI 2026 & 146.80 & 11.20
& 72.32 & 59.06 & 79.47 & 65.94
& 84.12 & 75.69 & 90.96 & 83.41 \\

TIRNet~\cite{shi2026tirnet}
& MICCAI 2026 & 41.10 & 24.10
& 75.41 & 62.77 & 81.38 & 68.61
& 84.77 & 76.47 & 91.23 & 83.88 \\
\midrule
\rowcolor{gray!15}
\textbf{DHA-Net}
& \textbf{—} & 38.89 & 63.32
& \textbf{75.95} & \textbf{63.35}
& \textbf{81.74} & \textbf{69.12}
& 84.80 & \textbf{76.69}
& \textbf{91.63} & \textbf{84.55} \\
\bottomrule
\end{tabular}
}
\caption{Quantitative comparison of DHA-Net on MosMedData+ and QaTa-COV19. Best results are highlighted in bold.}
\label{tab:comparison}
\end{table*}

\subsection{Memory-Aware Feature Aggregation}
To integrate global textual context with decoupled semantics, we propose the Memory-Aware Feature Aggregation (MFA) module, which structures the decoupled features into a dual-semantic memory bank for query-driven retrieval.
\paragraph{Location Prior Modulation.}
The location representation $F_{\mathrm{loc}}$ first produces a spatial prior that modulates the abnormality representation $F_{\mathrm{abn}}$:
\begin{equation}
\begin{aligned}
M_{\mathrm{loc}}
  &= \sigma\bigl(\operatorname{Conv}_{1\times1}(F_{\mathrm{loc}})\bigr), \\
\hat{F}_{\mathrm{abn}}
  &= F_{\mathrm{abn}} \odot \bigl(1 + s_{\mathrm{loc}}M_{\mathrm{loc}}\bigr),
\end{aligned}
\end{equation}
where $\odot$ denotes element-wise multiplication and $s_{\mathrm{loc}}$ is a learnable scaling coefficient.
This modulation enhances abnormality responses within the predicted anatomical region while preserving the original abnormality evidence through the residual formulation.
\paragraph{Query-Guided Memory Retrieval.}
To weight location and lesion cues dynamically across diverse clinical cases, we first construct a dual-semantic memory bank with a location memory $M_{1} = F_{\mathrm{loc}} + \tau_{\mathrm{loc}}$ and an abnormality memory $M_{2} = \hat{F}_{\mathrm{abn}} + \tau_{\mathrm{abn}}$, where $\tau_{\mathrm{loc}}$ and $\tau_{\mathrm{abn}}$ are learnable memory-type embeddings that distinguish the two semantic sources. Then, the holistic feature $F_{\mathrm{all}}$ serves as the query in cross-attention to selectively retrieve relevant location and abnormality cues from the memory bank:
\begin{equation}
\begin{aligned}
& Q = F_{\mathrm{all}}, \\
& K = V = [M_1; M_2], \\
& F_{\mathrm{mem}} = \operatorname{CA}(Q, K, V),
\end{aligned}
\end{equation}
where $[\cdot;\cdot]$ denotes token-wise concatenation. Guided by the global context in $F_{\mathrm{all}}$, the retrieved memory $F_{\mathrm{mem}}$ adaptively aggregates decoupled cues instead of uniform fusion.
\paragraph{Adaptive Residual Memory Integration.}
To preserve holistic spatial context and fine-grained lesion details, we combine the retrieved memory feature $F_{\mathrm{mem}}$ with the holistic representation $F_{\mathrm{all}}$ and the location-modulated abnormality representation $\hat{F}_{\mathrm{abn}}$ through learnable gates $\alpha_{1}, \alpha_{2}$:
\begin{equation}
    F_{\mathrm{out}} = F_{\mathrm{all}} + \alpha_{1}F_{\mathrm{mem}} + \alpha_{2}\hat{F}_{\mathrm{abn}},
\end{equation}
which is subsequently passed to the segmentation decoder to generate the final mask $O$.

\paragraph{Training Objective.}
Our DHA-Net is trained end-to-end using a segmentation loss and two OT-inspired hyperbolic losses:
{\small
\begin{equation}
    \mathcal{L} = \mathcal{L}_{\mathrm{seg}} + \lambda_{\mathrm{align}} \mathcal{L}_{\mathrm{align}} + \lambda_{\mathrm{encap}} \mathcal{L}_{\mathrm{encap}},
\end{equation}
}%
where $\mathcal{L}_{\mathrm{seg}}$ comprises the Dice and cross-entropy losses, and $\lambda_{\mathrm{align}}, \lambda_{\mathrm{encap}} > 0$ are loss weighting coefficients.
%
%

\section{Experiments}
\label{sec:experiments}

\subsection{Datasets and Metrics}
We evaluate DHA-Net on MosMedData+~\cite{morozov2020mosmeddata} with 2{,}729 CT slices and QaTa-COV19~\cite{degerli2022osegnet} with 9{,}258 X-rays, following LViT's splits~\cite{li2024lvit}.
Performance is assessed using sample-level (m-Dice, m-IoU) and globally aggregated (g-Dice, g-IoU) metrics.
\subsection{Implementation Details}
DHA-Net is implemented in PyTorch on a single NVIDIA A40 GPU, using a frozen CLIP ViT-B/32~\cite{radford2021learning} text encoder.
On both datasets, we train with batch size 32 using AdamW~\cite{loshchilov2018decoupled} (weight decay $10^{-5}$), a 15-epoch linear warm-up to $3\times10^{-4}$, and cosine annealing down to $10^{-6}$.
Early-stopping patience is set to 50 epochs for MosMedData+ and 100 for QaTa-COV19.

\subsection{Comparative Experiments}
We compare DHA-Net against both vision-only and language-guided baselines on MosMedData+ and QaTa-COV19, and summarize the quantitative results in Table~\ref{tab:comparison}.
On MosMedData+, DHA-Net achieves the best performance across all metrics, outperforming TIRNet by 0.54, 0.58, 0.36, and 0.51 points in m-Dice, m-IoU, g-Dice, and g-IoU, respectively.
On QaTa-COV19, DHA-Net achieves the highest m-IoU, g-Dice, and g-IoU, outperforming TIRNet by 0.22, 0.40, and 0.67 points.
Meanwhile, DHA-Net remains competitive with RecLMIS in m-Dice.
Qualitative comparisons in Figure~\ref{fig:qualitative} further support these findings, showing that DHA-Net yields more accurate boundary delineation across diverse clinical cases.
Guided by the aligned hierarchical priors, our model suppresses false positives in background regions and reduces false negatives in subtle lesion areas.
\begin{figure}[t]
\centering
\begin{tabular}{@{}c@{\hspace{0.012\columnwidth}}c@{\hspace{0.012\columnwidth}}c@{}}
\includegraphics[width=0.325\columnwidth]{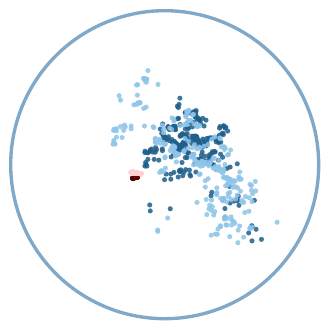} &
\includegraphics[width=0.325\columnwidth]{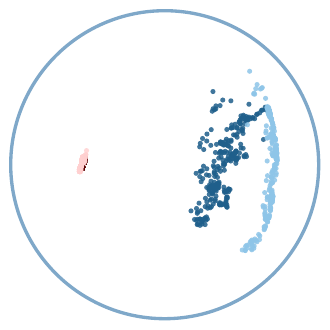} &
\includegraphics[width=0.325\columnwidth]{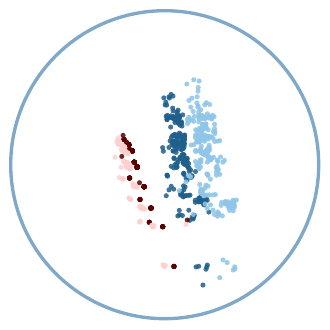} \\[0.15em]
(a) & (b) & (c)
\end{tabular}\\[0.35em]
\begin{tabular}{@{}c@{\hspace{0.9em}}c@{\hspace{0.9em}}c@{\hspace{0.9em}}c@{}}
\hypdot{HypImageLoc}~Image-Loc &
\hypdot{HypImageAbn}~Image-Abn &
\hypdot{HypReportLoc}~Report-Loc &
\hypdot{HypReportAbn}~Report-Abn
\end{tabular}
\caption{Tangent-space PCA visualization of hyperbolic embeddings on MosMedData+.
(a)~Direct point mapping.
(b)~RHGA without DOTA-Loss.
(c)~Full HHA.}
\label{fig:hyperbolic}
\end{figure}

\begin{table}[t]
\centering
{\small
\setlength{\tabcolsep}{4pt}
\begin{tabularx}{\columnwidth}{c c c c *{4}{Y}}
\toprule
ID & STD & MFA & HHA &
m-Dice & m-IoU & g-Dice & g-IoU \\
\midrule
A0 & \ding{55} & \ding{55} & \ding{55} & 72.78 & 59.53 & 79.36 & 65.78 \\
A1 & \ding{51} & \ding{55} & \ding{55} & 74.01 & 60.70 & 79.68 & 66.22 \\
A2 & \ding{51} & \ding{51} & \ding{55} & 75.05 & 62.27 & 81.49 & 68.76 \\
A3 & \ding{51} & \ding{55} & \ding{51} & 75.31 & 62.38 & 80.74 & 67.70 \\
\rowcolor{gray!15}A4 & \ding{51} & \ding{51} & \ding{51} & \textbf{75.95} & \textbf{63.35} & \textbf{81.74} & \textbf{69.12} \\
\bottomrule
\end{tabularx}
}
\caption{Ablation study of key modules on MosMedData+.}
\label{tab:ablation_modules}
\end{table}

\begin{table}[H]
\centering
{\small
\setlength{\tabcolsep}{4pt}
\begin{tabularx}{\columnwidth}{c c *{4}{Y}}
\toprule
ID & Mapping & m-Dice & m-IoU & g-Dice & g-IoU \\
\midrule
R0 & From origin & 75.68 & 62.81 & 81.63 & 68.96 \\
\rowcolor{gray!15}R1 & Rel.\ to $\mu_{\mathrm{loc}}$ & \textbf{75.95} & \textbf{63.35} & \textbf{81.74} & \textbf{69.12} \\
\bottomrule
\end{tabularx}
}
\caption{Comparison of origin-based and location-relative mappings in RHGA on  MosMedData+. }
\label{tab:ablation_relative}
\end{table}

\subsection{Ablation Studies}
\label{sec:ablation}
\paragraph{Effectiveness of Key Modules.}
Table~\ref{tab:ablation_modules} summarizes the incremental contributions of STD, MFA, and HHA on MosMedData+.
The baseline employs a CNN visual encoder and a frozen CLIP text encoder, injecting holistic report guidance via a single cross-attention branch before decoding.
Introducing STD improves m-Dice by 1.23 points over the baseline, confirming the benefit of decoupling holistic reports.
Furthermore, integrating MFA or HHA increases m-Dice by 1.04 and 1.30 points, demonstrating the effectiveness of memory-aware feature aggregation and hyperbolic pseudo-Gaussian modeling.
Combining all three modules, the full framework achieves the best performance.
These results highlight the complementary contributions of our proposed components in guiding accurate dense prediction.
\begin{table}[t]
\centering
{\small
\setlength{\tabcolsep}{4pt}
\begin{tabularx}{\columnwidth}{c c *{4}{Y}}
\toprule
ID & LLM & m-Dice & m-IoU & g-Dice & g-IoU \\
\midrule
L0 & Qwen3.7-Plus & 75.77 & 62.86 & 80.71 & 67.65 \\
L1 & DeepSeek-V4-Flash & 75.65 & 62.80 & 81.31 & 68.51 \\
\rowcolor{gray!15}L2 & DeepSeek-V4-Pro & \textbf{75.95} & \textbf{63.35} & \textbf{81.74} & \textbf{69.12} \\
\bottomrule
\end{tabularx}
}
\caption{Performance comparison of using different LLMs for the STD module on \mbox{MosMedData+}.}
\label{tab:ablation_llm}
\end{table}

\begin{table}[H]
\centering
{\small
\setlength{\tabcolsep}{4pt}
\begin{tabularx}{\columnwidth}{c c *{4}{Y}}
\toprule
ID & Fusion & m-Dice & m-IoU & g-Dice & g-IoU \\
\midrule
F0 & Direct addition & 75.52 & 62.73 & 81.40 & 68.64 \\
F1 & Standard CA & 75.54 & 62.82 & 80.09 & 66.80 \\
\rowcolor{gray!15}F2 & MFA (Ours) & \textbf{75.95} & \textbf{63.35} & \textbf{81.74} & \textbf{69.12} \\
\bottomrule
\end{tabularx}
}
\caption{Comparison of different feature fusion strategies in the MFA module on MosMedData+.}
\label{tab:ablation_fusion}
\end{table}

\paragraph{Role of Relative Mapping in RHGA.}
Table~\ref{tab:ablation_relative} shows that our location-relative mapping consistently outperforms origin-based mapping across all metrics.
This confirms that anchoring the abnormality distribution to its location bounds the semantic scope, preventing spatial scattering caused by origin-based embeddings.
Furthermore, Figure~\ref{fig:hyperbolic} illustrates that full HHA yields a clearer location--abnormality separation and tighter cross-modal alignment than direct point mapping or omitting DOTA-Loss.
\paragraph{Impact of LLMs.}
Table~\ref{tab:ablation_llm} compares three offline large language models (LLMs) used in the STD module.
All three models achieve consistently strong sample-level performance, with m-Dice differing by at most 0.30 points, showing that our framework does not rely on a specific LLM.
Among them, DeepSeek-V4-Pro performs best across all metrics and is therefore adopted as the default.

\paragraph{Effect of MFA.}
Table~\ref{tab:ablation_fusion} compares direct addition, standard cross-attention, and our MFA module.
MFA outperforms direct addition by 0.43, 0.62, 0.34, and 0.48 points in m-Dice, m-IoU, g-Dice, and g-IoU, respectively.
Furthermore, it improves g-Dice and g-IoU by 1.65 and 2.32 points over standard cross-attention, highlighting the advantage of memory-aware adaptive feature aggregation for dense prediction.

\begin{figure}[t]
\centering
\begin{tabular}{@{}c@{\hspace{0.015\columnwidth}}c@{}}
\includegraphics[width=0.49\columnwidth]{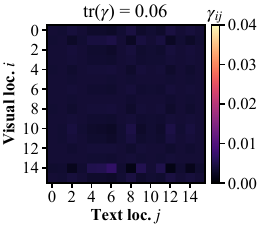} &
\includegraphics[width=0.49\columnwidth]{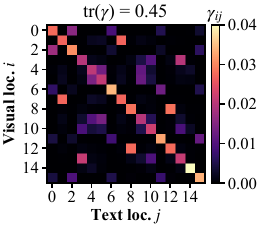} \\[-0.3em]
(a) & (b)
\end{tabular}
\captionsetup{skip=2pt}
\caption{Visualization of cross-modal optimal transport plans on \mbox{MosMedData+}. (a)~Without $\mathcal{L}_{\mathrm{align}}$; (b)~With $\mathcal{L}_{\mathrm{align}}$.
}
\label{fig:ot_coupling}
\end{figure}

\paragraph{Effect of CM-Loss.}
Figure~\ref{fig:ot_coupling} evaluates CM-Loss ($\mathcal{L}_{\mathrm{align}}$) using an offline Sinkhorn diagnostic~\cite{cuturi2013sinkhorn} on $N=16$ matched image--report pairs.
Incorporating CM-Loss raises the diagonal transport mass from $0.06$ (near the chance level of $1/N=0.0625$) to $0.45$, concentrating the coupling along matched pairs and confirming distribution-level alignment.
Note that Sinkhorn is used solely for offline diagnosis, whereas the model training strictly follows the closed-form objective in Equation~\ref{eq:align}.

\begin{figure}[t]
\centering
\begin{tabular}{@{}c@{}}
  \includegraphics[width=0.95\columnwidth]{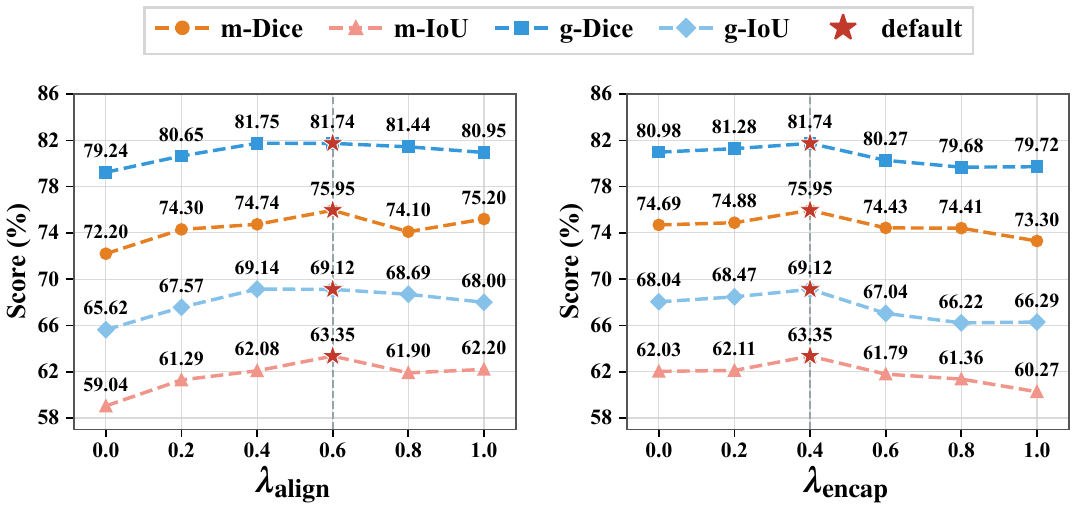}
  \\[-0.3em]
  \makebox[0.95\columnwidth][l]{%
    \hspace*{0.2602\columnwidth}\makebox[0pt]{(a)}%
    \hspace*{0.4880\columnwidth}\makebox[0pt]{(b)}%
  }
\end{tabular}
\captionsetup{skip=2pt}
\caption{Hyperparameter sensitivity analysis on MosMedData+.
(a)~$\lambda_{\mathrm{align}}$; (b)~$\lambda_{\mathrm{encap}}$.}
\label{fig:gamma_lambda}
\end{figure}

\paragraph{Hyperparameter Sensitivity.}
Figure~\ref{fig:gamma_lambda} analyzes the loss weights $\lambda_{\mathrm{align}}$ and $\lambda_{\mathrm{encap}}$ by varying each independently.
Increasing $\lambda_{\mathrm{align}}$ from 0 to 0.6 raises m-Dice from 72.20\% to 75.95\%, while g-Dice remains high over $[0.4, 0.8]$; thus, $\lambda_{\mathrm{align}}=0.6$ balances sample-level and global performance.
For $\lambda_{\mathrm{encap}}$, all metrics peak at 0.4 and decline at larger values, indicating that overly strong encapsulation constraints hinder segmentation.
Accordingly, $\lambda_{\mathrm{align}}=0.6$ and $\lambda_{\mathrm{encap}}=0.4$ are used in all experiments.
\section{Conclusion}
In this work, we propose DHA-Net to model cross-modal anatomical hierarchies in LMIS.
First, we design STD to disentangle clinical reports into location and abnormality entities.
We then introduce HHA, combining RHGA for location-anchored hyperbolic pseudo-Gaussian modeling with the Bures--Wasserstein-inspired DOTA-Loss to encourage intra-modal containment and cross-modal alignment.
Finally, we develop MFA to adaptively retrieve these hierarchical priors for dense prediction.
Experiments on MosMedData+ and QaTa-COV19 show that our method achieves state-of-the-art overall performance.


\bibliography{aaai2027}


\end{document}